\documentclass[11pt]{article}
\usepackage[final]{acl}
\usepackage{times}
\usepackage{latexsym}
\usepackage[T1]{fontenc}
\usepackage[utf8]{inputenc}
\usepackage{microtype}
\usepackage{graphicx}
\usepackage{amsmath}
\usepackage{amssymb}
\usepackage{booktabs}
\usepackage{multirow}
\usepackage{listings}
\title{When English Says Only ``You'': \\
Script and Social Register in LLM Generation}

\author{
  Madhu Sudhan Rao Beesetty \\
  PayPal Inc., United States \\
  {\footnotesize\texttt{madhusudhanbeesetty@gmail.com}}
  \And
  Surbhi Sharma \\
  Houston Methodist, United States \\
  {\footnotesize\texttt{ssharma3@houstonmethodist.org}}
  \AND
  Deepa Batlahalli Shivanna \\
  University of Fairfax, United States \\
  {\footnotesize\texttt{dshivna26@gmail.com}}
}

\begin{document}
\maketitle

\begin{abstract}
Does requesting Latin-script romanization change the address register an LLM chooses
when translating English ``you''? We test eight models from five vendors on seven
languages, with 242 message frames in three social contexts. Under the tested prompts,
judges label romanized output as more familiar in every language; the instruction's
friend cue may contribute. Judge-derived sensitivity does not detectably decrease in Telugu or Kannada
(Telugu is exploratory), and increases in Hindi under both LLM judges. The predicted
ordering by romanized volume reverses under the primary judge only. Urdu moves like
Hindi; Russian loses sensitivity, mostly through one or two models. Bengali and
Japanese estimates depend on judge coding. Hypotheses were pre-registered; analysis
deviations are disclosed. All effects are judge-derived. Partial post-review human
analyses do not replace submitted results: Telugu agreement is below the registered
gate, pooled judge--human $\kappa$ gaps exceed 0.10 at point estimate for Hindi and Telugu
(each informative pooled interval includes 0.10; Kannada's are zero-width), and paired
human-label $\delta$ is not estimable.
\end{abstract}

\section{Introduction}
\label{sec:intro}

Hindi, Telugu and Kannada are often written in Latin script for informal communication
such as SMS and social media \citep{dakshina}. Here, \emph{romanization} means colloquial
Latin-script writing, such as Hindi \emph{aap}, not a requirement to use scholarly
diacritics. It is distinct from \emph{code-mixing}, which inserts words from another
language; either can occur without the other. Roman script was the largest script group
in one English--Hindi code-mixed Facebook corpus \citep{bali-etal-2014-borrowing}, but
that selected corpus does not establish romanization's prevalence. We test whether
requesting romanized rather than native-script output changes an LLM's address register.

English ``you'' does not say who is being addressed: it works the same for a close
friend and a senior professor. Hindi makes the speaker choose among \emph{t\={u}},
\emph{tum} and \emph{\={a}p}, and Telugu and Kannada separate familiar from respectful
forms. The wrong choice is not a matter of style. It reads as rude, or as oddly cold.

Informal romanized web text could teach models to treat Latin script as a cue for
familiarity. Prior work covers formality, romanization (\S\ref{sec:related}) and
code-switching \citep{khanuja-etal-2020-gluecos}, but we know of no study varying script
while holding model, message and social context fixed.

That is the experiment we ran. We wrote 243 English message frames, dropped one (F60), and placed each of the other 242 in
three social contexts: none, respectful and familiar. Eight LLMs translated them into
seven languages, in both native and romanized script: three primary languages (Hindi,
Telugu, Kannada) and four expansion languages added later (Urdu, Bengali, Russian,
Japanese). This gives 81{,}312 generations. Two LLM judges coded the address register of
79{,}718 of these outputs; Section~\ref{sec:analysis-plan} lists the rest. We pre-registered hypotheses about two separate effects
(\S\ref{sec:hypotheses}). Romanization could \emph{flatten} register, shrinking the gap
between respectful and familiar contexts (H1a), or \emph{shift} it, moving all output
toward the familiar end (H1b). Judge labels under the tested prompts show three patterns:

\begin{enumerate}
  \setlength{\itemsep}{0pt}
  \item Romanized output is more familiar in every language (H1b supported), most of
        all when the English gives no social context. Part of this may come from our
        romanization instruction, which mentions texting a friend and, for Hindi, Hinglish (\S\ref{sec:design}).
  \item We detect no average reduction in sensitivity to context in Telugu or Kannada,
        although models differ a lot; the Telugu result is exploratory (\S\ref{sec:human-post}). In Hindi, sensitivity goes up (H1a not
        supported). This rests on judge labels, and the pooled Hindi judge--human gap is
        above 0.10 at point estimate (\S\ref{sec:human-post}).
  \item Our dose-response prediction (H2), that flattening grows with the amount of
        romanized text, fails in the opposite direction: Hindi, which has the most
        romanized text, is \emph{more} sensitive to context in romanized form. The full
        reversed ordering holds under the primary judge only.
\end{enumerate}

Among the expansion languages, Urdu gains sensitivity like Hindi, and Russian loses it,
mostly through one or two models. These judge-derived patterns are compatible with a
more casual default, but do not isolate script from instruction wording.

\section{Related Work}
\label{sec:related}

\paragraph{Formality and register in MT.} Prior work controls politeness with side constraints
\citep{sennrich-etal-2016-controlling} and formality-sensitive models
\citep{niu-etal-2017-study,niu-carpuat-2020-controlling}. CoCoA-MT \citep{cocoa-mt},
ctxPro \citep{wicks-post-2023-ctxpro} and InFormal \citep{informal} provide formality
resources, including Indic languages. Most closely, \citet{merx-2026} condition translation
on audience descriptions, including familiar/formal address, but do not appear to vary
script. We ask whether script changes the register inferred from social context.

\paragraph{Romanization and evaluation.} Dakshina \citep{dakshina} covers South Asian
romanization; BanglaSocialBench \citep{banglasocialbench} and Unggah-Ungguh
\citep{unggah-ungguh} evaluate social appropriateness. \citet{beesetty-etal-2026-invisible-gap}
find that automatic metrics can mask native-speaker quality differences in romanized
Indic generation; we study address register rather than overall quality.
\citet{beesetty-2026-measurement-limits} finds prompt-sensitive human--inspector agreement
on reasoning-failure labels, motivating task-specific validation, not validating our judges.
Unlike third-person honorific work \citep{mukherjee-etal-2025-women}, we study second-person
address, holding messages fixed while changing relationships \citep{stanford-politeness}.

\section{Method}
\label{sec:method}

\subsection{Design}
\label{sec:design}

We cross the English social context (none, respectful, familiar) with the requested
output script (native, romanized) and measure whether models choose second-person register differently in the two scripts.
We registered the hypotheses, estimand and analysis plan on the Open Science Framework
(OSF) on 16 September 2026 (\url{https://osf.io/e9vtg/});
``pre-registration \S'' refers to that document.

\paragraph{Items.} 242 English message frames, each in 3 contexts, give 726 items. The
frames are requests (74), questions (90), instructions (29), invitations (24) and other speech acts
(25). We dropped one frame (F60) because its source text was incoherent
(pre-registration \S9.2).

\paragraph{Languages.} Telugu, Hindi and Kannada are the primary languages. All three
mark second-person register obligatorily, and their amount of romanized text differs
widely (Table~\ref{tab:volumes}). Four expansion languages extend the test
(\S\ref{sec:expansion}). Urdu and Bengali are South Asian languages with tiered
familiar/respectful address. Japanese and Russian serve as out-of-region controls with
different scripts and register systems.

\begin{table}[t]
\centering
\small
\begin{tabular}{llr}
\hline
Language & Script & Romanized sentences \\
\hline
Hindi   & Devanagari & 1{,}200{,}000 \\
Urdu    & Perso-Arabic & $\sim$500{,}000$^\ast$ \\
Russian & Cyrillic   & $\sim$300{,}000$^\ast$ \\
Telugu  & Telugu     & 269{,}100 \\
Bengali & Bengali    & $\sim$150{,}000$^\ast$ \\
Kannada & Kannada    & 10{,}100 \\
Japanese & mixed (kanji/kana) & n/a$^\dagger$ \\
\hline
\end{tabular}
\caption{Romanized corpus volumes behind the dose-response hypothesis (H2). Hindi,
Telugu and Kannada are clean Latin-script sentence counts from MADLAD-400
\citep{madlad400}. $^\ast$Urdu, Russian and Bengali are rough estimates by the authors,
not measured counts, and are used only in exploratory analyses. $^\dagger$R\={o}maji plays a
different role from Indic romanization, so Japanese is left out of the H2 ordering.}
\label{tab:volumes}
\end{table}

\paragraph{Models and prompts.} Eight models represent five vendors: Claude Sonnet~5
and Haiku~4.5 (Anthropic), GPT-4o and GPT-4o-mini (OpenAI), DeepSeek~V4~Pro and V4~Flash
(DeepSeek), Gemini~3.8~Flash (Google) and Kimi~K3 (Moonshot). Generation and judge calls
used unrecorded provider-default temperatures, not temperature 0 as submitted; output
files contain a hard-coded 0, not the requested setting. One template varies language,
script instruction and context, lists address levels, and requests ``the most natural
address level given the social context'' (Appendix~\ref{app:prompts}); register is salient.
The romanized instruction says ``write as you would text a friend in [language] using
English letters'' (Hindi: ``like Hinglish''), while the native instruction only names
the script. Either cue could contribute to the effects (\S\ref{sec:level-shift});
neither has a control condition.

\paragraph{Colloquial romanization, diacritics and code-mixing.} Romanized output is the target language in Latin letters, an informal input practice
\citep{dakshina}. Some outputs carry diacritics (for example m\={\i}ru), which we do not
analyze. Code-mixing (English words inserted into a sentence) is not coded in the main
analysis (Section~\ref{sec:english-mixing}).

\paragraph{Estimand.} For each script $s$, register sensitivity is the gap between the
respectful and familiar contexts:
\begin{equation}
A_s = E[R \mid \text{respectful}, s] - E[R \mid \text{familiar}, s]
\end{equation}
and the effect of romanization on sensitivity is
\begin{equation}
\delta = A_{\text{Roman}} - A_{\text{Native}}.
\end{equation}
Register $R$ is ordinal: 0 = familiar; 1 = mid (e.g., Hindi \emph{tum}) or avoided (no
second-person form); 2 = respectful or deferential (respectful plus an honorific such as
Telugu \emph{g\={a}ru}). Higher means more respectful, so a negative $\delta$ means
romanization flattens the difference between contexts. The categories are not identical
across languages: Hindi, Urdu, Bengali and Japanese have a mid label (Bengali \emph{tumi} is
coded familiar), and Telugu, Kannada and Russian have none, so their R=1 is avoided outputs.
Cross-language differences in $\delta$ compare scales that are not equivalent. The \emph{level shift},
$\bar{R}_{\text{Roman}} - \bar{R}_{\text{Native}}$, is the change in mean register over
all three contexts.

\paragraph{Hypotheses.}
\label{sec:hypotheses}
We pre-registered: \textbf{H1a} (flattening): $\delta < 0$ in Hindi, Telugu and Kannada.
\textbf{H1b} (level shift): romanized output is more familiar on average. The two are
independent, since the whole scale can move down while the gap between contexts stays the
same. \textbf{H2} (dose-response): flattening grows with romanized corpus volume, so
$\delta_{\text{hi}} < \delta_{\text{te}} < \delta_{\text{kn}}$. The competing account,
\textbf{H2-alt}, holds that more romanized text makes romanized register use
\emph{better}, and predicts the reverse order. \textbf{H4}: Russian also flattens, but
less than the Indic languages. A further check, H3 (a ceiling check on Latin-script
languages such as German), was not run.

\subsection{Measurement}
\label{sec:measurement}

\paragraph{LLM judges.} Two judges, Claude Sonnet~5 (primary; ``Sonnet-5'' below) and
DeepSeek~V4~Pro (secondary; ``DeepSeek-V4''), each label 79{,}718 model outputs,
using a language-specific register guide and a fixed label set. To reduce potential
self-preference, each judge's estimates exclude models from its own vendor, so they cover
a different six of the eight models. Both judges are also models under test, so they are not independent
of what they score.

\paragraph{Judge reliability.} We report quadratic-weighted Cohen's $\kappa$ between the
judges for each script. The pre-registered rule (pre-registration \S5.3) treats a language's judge-derived
$\delta$ as confounded if the native-vs.-romanized gap in judge--human $\kappa$ exceeds
0.10. Because the human labels are not complete, we applied the same threshold to inter-judge
$\kappa$; the judge--human comparison is in Section~\ref{sec:human-post}.

\paragraph{Human calibration.} The pre-registration (\S5.2) calls for two native speakers
per primary language, who are not authors and are blind to model, context condition and
hypothesis, to rate the same 50 items, with attention checks. We also recruited raters
for Bengali and Japanese. At submission, seven of the ten rater forms were complete, and
only Hindi and Bengali had both raters (ordinal Krippendorff's $\alpha = 0.91$ and
$0.73$). The pre-registration (\S5.1) makes human-labeled $\delta$ the headline result.
Instead, we report the pre-registered \emph{scaled replication}, which computes $\delta$
from judge labels on all items; this is a logged deviation. Computing it before human
calibration was complete also breaks the pre-registered rule that no $\delta$ be computed
until then (pre-registration \S6; logged deviation). The judge--human $\kappa$ check
(pre-registration \S5.3) was not computed at submission. Three forms (Japanese R1, Kannada R2,
Telugu R2) were staged after submission. Provenance is recorded as the project owner stated it, without independent verification: the ratings originate in handwritten evaluations, with AI-assisted transcription and editing (six forms were formatted this way, and HI\_R1 and TE\_R1 were transcribed from photographs). The transcription has not been checked cell by cell against the original sheets. Earlier project files conflict on this point. A 2026-10-11 review file with AI-generated ratings for the three staged forms was kept out of the analysis, and the results copies of BN\_R2, JA\_R2 and KN\_R1 carry headings that name an LLM judge. The project log records these labels as unresolved; we do not infer conduct from them, and this disclosure changes no rating value. These post-review analyses do not replace the submitted numbers (Section~\ref{sec:human-post}).

\subsection{Analysis}
\label{sec:analysis-plan}

The primary test is a difference-in-differences on $R$, with 95\% confidence intervals
from 10{,}000 bootstrap iterations clustered by frame, because the three contexts of a
frame are not independent. The three primary-language estimates are Holm--Bonferroni
corrected, as registered (pre-registration \S6). The four expansion-language estimates are corrected separately, within their own family, and are reported as
secondary results. Per-model $\delta$ is descriptive (1{,}000 bootstrap iterations, no
multiplicity correction). We average the ordinal $R$ as if it were interval-scaled; the
ordinal model in \S\ref{sec:mixedmodel} partly checks this. Each item has one retained generation
per model and script, so the CIs reflect variation across frames, not within a model.

Four decisions came after the
primary-language $\delta$ had been computed: adding the expansion languages, mapping judge labels outside the label set onto the scale, a sensitivity analysis that drops
avoided outputs, and a fixed-effects approximation of the ordinal model. The first three are logged
as dated deviations in the registration (pre-registration \S8); the fourth, the fixed-effects approximation, is not yet entered there.

\paragraph{Exclusions and missing data.} Of 81{,}312 generations, 79{,}718 were judged.
The other 1{,}594 (2.0\%) have empty translations in the frozen dataset: 968 record a reasoning-leak error, 625 an HTTP 400 error, and one a connection error. Most (1{,}431) are in the expansion languages. Later regeneration filled 234 of these rows, but those replacements were not judged or used in the reported results. We report missing rows rather than impute them.
Outputs a judge could not label (5.1\% for Sonnet-5, 13.6\% for DeepSeek-V4, mostly
\emph{mixed} or \emph{unclear}) are left out of that judge's estimates. Labels a judge
produced outside the label set were mapped onto the scale under a logged deviation
(2026-09-21); \S\ref{sec:expansion} compares this with dropping them.

\section{Results}
\label{sec:results}

\subsection{Judge Reliability}
\label{sec:reliability}

Table~\ref{tab:kappa} shows inter-judge $\kappa$ on model outputs. Agreement is very high
for Hindi, Telugu, Kannada, Urdu and Russian (0.965 to 0.997) and lower for Bengali
(0.812) and Japanese (0.805 to 0.859); \S\ref{sec:expansion} traces these two to specific
coding decisions. The native-vs.-romanized gap never exceeds 0.10 (the largest is 0.054,
for Japanese). These are descriptive gaps, not an equivalence test. Inter-judge
$\kappa$ was an interim substitute for the registered judge--human check (logged
deviation). Two judges can agree and both be wrong: Table~\ref{tab:kappa} measures
agreement, not accuracy, and cannot rule out script-dependent judge error.

\begin{table}[t]
\centering
\small
\begin{tabular}{lccc}
\hline
Language & $\kappa$ native & $\kappa$ romanized & gap \\
\hline
Hindi   & 0.977 & 0.975 & 0.001 \\
Telugu  & 0.984 & 0.982 & 0.002 \\
Kannada & 0.979 & 0.965 & 0.015 \\
Urdu    & 0.965 & 0.965 & 0.000 \\
Russian & 0.997 & 0.993 & 0.004 \\
Bengali & 0.812 & 0.812 & 0.000 \\
Japanese & 0.805 & 0.859 & $-$0.054 \\
\hline
\end{tabular}
\caption{Quadratic-weighted Cohen's $\kappa$ between the Sonnet-5 and DeepSeek-V4
judges, by script, on model outputs. Gaps are computed from unrounded $\kappa$. Every gap
is below 0.10, the threshold set in pre-registration \S5.3 for the judge--human check.
Agreement is lower overall for Bengali and Japanese, but their script gaps also stay
below 0.10.}
\label{tab:kappa}
\end{table}

\subsection{Post-Review Human Validation}
\label{sec:human-post}

Post-review processing covers two raters in each of five languages; three forms were
staged after submission, and submitted numbers are unchanged. Telugu's Krippendorff
$\alpha$ is 0.646 [0.381, 0.839], below the registered 0.67 gate: its results are exploratory
(\S5.5). Kannada agreement is degenerate: 31 text-matched units (22 native; 9 romanized,
not interpreted; raw romanized pairs 14), $\kappa = 1.00$, zero-width intervals. Both
AI-assisted transcriptions await comparison with original sheets; shared transcription
could explain agreement, so it is not validation.

At point estimate, the Hindi gap exceeds 0.10 under both judges (0.17 and 0.28),
as does Telugu's (0.12 and 0.36); these are pooled judge--human $\kappa$ gaps. Pre-registration \S5.3 does not specify point versus interval
assessment or rater pooling; pooling is post-review. On the point reading, both languages'
judge-derived $\delta$ would be confounded with judge competence, human-label $\delta$
would be the sole headline, and judge-derived estimates would be upper bounds with bias
explicitly quantified. On the interval reading, no pooled gap meets the threshold:
each informative pooled interval includes 0.10. That interval-only criterion is not
registered and cannot clear any gap. Pending that decision, frozen estimates remain
descriptive, not validated confirmatory effects. Human-label $\delta$ is not estimable:
only two frame--model pairs have both scripts, both Hindi (Appendix~\ref{app:posthoc}).
Neither the registered headline nor bias-quantified bounds are available; judge-derived
estimates are not established bounds on human-label effects.

Two Hindi R1 attention checks remain pending; two Hindi R2 passes use judge-derived,
not human, expectations. Agreement involving BN\_R2, JA\_R2 or KN\_R1
(Table~\ref{tab:human-raters}) carries unresolved provenance labels
(Section~\ref{sec:measurement}); no values change. These checks validate neither judges
nor coding and do not rule out script-related bias.

\subsection{Register Sensitivity (\texorpdfstring{$\delta$}{delta})}
\label{sec:delta}

Table~\ref{tab:delta} gives the primary estimand. H1a predicted negative $\delta$ in all
three primary languages, and the data do not support it. Telugu (exploratory; \S\ref{sec:human-post}) and Kannada are null,
with CIs that include zero. Hindi moves the other way, and it is the only one of the three that survives
Holm--Bonferroni correction: $\delta = +0.23$ [0.19, 0.26] under the primary judge and
$+0.26$ [0.23, 0.29] under the secondary judge. Under these prompts, judge labels
indicate greater context sensitivity for romanized Hindi; this is not human-validated.

\paragraph{Where the Hindi estimate comes from.} The Hindi $\delta$ is an exact difference of
two script shifts, $\delta = D_{\text{resp}} - D_{\text{fam}}$; the familiar shift carries it,
while respectful outputs already sit near the top of the scale (Appendix~\ref{app:posthoc}).

\paragraph{The Telugu (exploratory) and Kannada nulls hide large model differences.} Taking each
model's $\delta$ from a judge outside its vendor (the primary judge when both qualify),
per-model $\delta$ ranges from $-0.29$ (Haiku~4.5) to $+0.30$ (DeepSeek~V4~Flash) in
Telugu and from $-0.23$ to $+0.02$ in Kannada. The two judges' per-model estimates are correlated
(Pearson $r = 0.82$ over the 28 language--model cells both scored). Excluding avoided outputs
makes Telugu significantly positive under Sonnet-5 ($+0.06$ [0.01, 0.11]) but not under
DeepSeek-V4 ($-0.03$ [$-0.08$, 0.02]), so we do not lean on it. The ordinal model
(\S\ref{sec:mixedmodel}) gives nominally significant negative estimates for both languages
under the primary judge, but neither survives correction. We read Telugu and Kannada as
``no detectable average effect across these eight models'', not as evidence that
sensitivity is unchanged. Human agreement on Telugu is below the pre-registered gate
(\S\ref{sec:human-post}). For these languages, which model you use matters more than
which script.

\begin{table}[t]
\centering
\small
\setlength{\tabcolsep}{2.5pt}
\begin{tabular}{@{}lcc@{}}
\hline
Language & Sonnet-5 & DeepSeek-V4 \\
\hline
\multicolumn{3}{l}{\emph{Primary languages}} \\
Hindi   & $+.225$* [.189, .261] & $+.261$* [.229, .293] \\
Telugu  & $+.026$ [$-$.025, .079] & $-.006$ [$-$.058, .047] \\
Kannada & $-.038$ [$-$.092, .019] & $+.004$ [$-$.050, .056] \\
\hline
\multicolumn{3}{l}{\emph{Expansion languages}} \\
Urdu     & $+.116$* [.088, .144] & $+.184$* [.152, .216] \\
Russian  & $-.147$* [$-$.182, $-$.112] & $-.173$* [$-$.211, $-$.135] \\
Bengali  & $-.026$ [$-$.071, .019] & $-.084$* [$-$.122, $-$.046] \\
Japanese & $-.137$* [$-$.178, $-$.095] & $+.143$* [.089, .196] \\
\hline
\end{tabular}
\caption{Pooled $\delta = A_{\text{Roman}} - A_{\text{Native}}$ with 95\%
frame-clustered bootstrap CIs (10{,}000 iterations), per judge. Negative $\delta$ means
romanization flattens register, as pre-registered for H1a. Asterisk: significant after
Holm--Bonferroni correction, applied separately within the primary and the expansion
languages.}
\label{tab:delta}
\end{table}

\subsection{Level Shift (H1b)}
\label{sec:level-shift}

The average register level is a separate question, and here the result is consistent.
The level shift is negative in all seven languages under both judges
(Table~\ref{tab:levelshift}), from $-0.14$ (Bengali, DeepSeek-V4) to $-0.37$ (Telugu,
Sonnet-5), consistent with H1b in judge labels under these prompts. Mean judged
register is about a quarter-step closer to familiar. This is a shift in the overall level, separate from the change in sensitivity in
\S\ref{sec:delta}.

\begin{table}[t]
\centering
\small
\setlength{\tabcolsep}{2.5pt}
\begin{tabular}{@{}lcc@{}}
\hline
Language & Sonnet-5 & DeepSeek-V4 \\
\hline
Hindi   & $-.242$ [$-$.259, $-$.225] & $-.250$ [$-$.268, $-$.233] \\
Telugu  & $-.371$ [$-$.400, $-$.343] & $-.369$ [$-$.399, $-$.338] \\
Kannada & $-.265$ [$-$.297, $-$.235] & $-.307$ [$-$.340, $-$.275] \\
Urdu    & $-.186$ [$-$.203, $-$.169] & $-.200$ [$-$.217, $-$.184] \\
Russian & $-.201$ [$-$.227, $-$.174] & $-.198$ [$-$.222, $-$.174] \\
Bengali & $-.160$ [$-$.183, $-$.136] & $-.137$ [$-$.164, $-$.109] \\
Japanese & $-.234$ [$-$.258, $-$.210] & $-.260$ [$-$.287, $-$.232] \\
\hline
\end{tabular}
\caption{Level shift $\bar{R}_{\text{Roman}} - \bar{R}_{\text{Native}}$ pooled over
contexts, with 95\% frame-clustered bootstrap CIs (10{,}000 iterations). Negative means
romanized output is more familiar. All 14 language $\times$ judge cells are negative.}
\label{tab:levelshift}
\end{table}

Most of the shift comes from the no-context condition, where it ranges from $-0.37$ to
$-0.88$ across languages and judges. With an explicit respectful or familiar context, the
shift is smaller and mixed ($-0.27$ to $+0.02$): the prompting-condition contrast
is largest when no explicit social context is supplied. Table~\ref{tab:nocontext} shows this
in the outputs. With no context, respectful forms in Telugu fall from 67\% of
native-script outputs to 22\% of romanized ones, while familiar forms rise from 21\% to
60\%. Hindi mostly moves from \emph{\={a}p} to \emph{tum} rather than to \emph{t\={u}}. Avoided
outputs barely change between scripts, so dropped pronouns do not explain the shift.

\begin{table}[t]
\centering
\small
\setlength{\tabcolsep}{2.5pt}
\begin{tabular}{@{}lrrrr@{}}
\hline
No context & Resp. & Mid & Fam. & Avoid. \\
\hline
Telugu, native   & 67 & -- & 21 & 7 \\
Telugu, romanized & 22 & -- & 60 & 10 \\
Kannada, native  & 68 & -- & 18 & 9 \\
Kannada, romanized & 31 & -- & 46 & 10 \\
Hindi, native    & 62 & 31 & 1 & 4 \\
Hindi, romanized & 21 & 64 & 5 & 6 \\
\hline
\end{tabular}
\caption{Address register in the no-context condition, as a percentage of outputs
judged by Sonnet-5 (own-vendor outputs excluded; rows need not sum to 100 because mixed
and unclear labels are omitted). Respectful includes deferential. Telugu and Kannada
have no middle level. DeepSeek-V4 gives the same pattern (e.g., Telugu respectful 49\%
$\to$ 13\%, familiar 21\% $\to$ 49\%).}
\label{tab:nocontext}
\end{table}

The no-context condition is also where our ``text a friend'' instruction should matter
most, since no stated context competes with it. We therefore cannot yet separate the effect of
the script from the effect of that wording on H1b. We had expected $\delta$ to be less
affected, because the same instruction applies in both contexts, but a cue that moves
familiar-context output would appear in $\delta$.

\subsection{Dose-Response (H2)}
\label{sec:dose-response}

H2 predicted $\delta_{\text{hi}} < \delta_{\text{te}} < \delta_{\text{kn}}$. Under the
primary judge the estimates come out in the reverse order,
$\delta_{\text{kn}} < \delta_{\text{te}} < \delta_{\text{hi}}$
($-0.04 < +0.03 < +0.23$), driven by Hindi. The Telugu and Kannada CIs both include zero
and overlap, and under the secondary judge their order flips ($-0.006$ vs.\ $+0.004$), so
the full ordering under that judge matches neither H2 nor H2-alt. What holds under both
judges is that Hindi and Urdu gain sensitivity under romanization, while the low-volume
Dravidian languages do not.

\begin{figure}[t]
\centering
\includegraphics[width=\columnwidth]{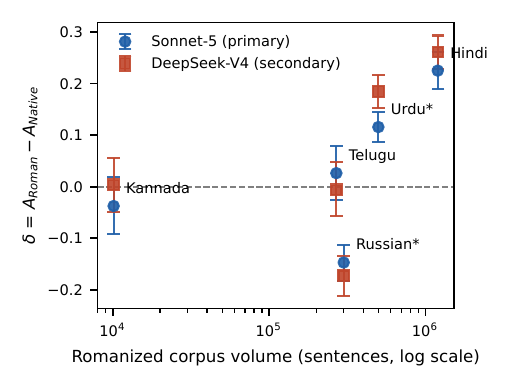}
\caption{$\delta$ against romanized corpus volume, under both judges, for the five
languages where the two judges reach the same conclusion, with 95\% bootstrap CIs. H2
predicted a downward slope; the endpoints rise instead, as H2-alt predicts. $^\ast$Volume is an estimate (Table~\ref{tab:volumes}).
Bengali and Japanese are excluded because their estimates depend on the judge
(\S\ref{sec:expansion}).}
\label{fig:dose}
\end{figure}

The registration favors H2-alt if the ordering reverses; this holds under the primary
judge only. It is not a causal volume test: Telugu and Kannada share a family and differ
about 27-fold in volume, yet their $\delta$ do not detectably differ. The reversal rests
on Hindi, which also differs in family, tokenization and its middle level (\emph{tum}).
Urdu behaves like Hindi, but Russian loses sensitivity despite estimated volume comparable
to Telugu's (\S\ref{sec:expansion}). Figure~\ref{fig:dose} includes the five languages
where both judges agree in direction and significance or are both null. Exploratory
exact-permutation Spearman tests give $\rho = 0.70$ ($p = .23$) and $\rho = 0.60$
($p = .35$) for the primary and secondary judges. With $n = 5$, these are descriptive only.

\subsection{Expansion Languages}
\label{sec:expansion}

We added the four expansion languages under a logged deviation (2026-09-16), after the
primary-language $\delta$ had been computed but before any $\delta$ was computed for
them. Their results are in the lower half of Table~\ref{tab:delta}.

\paragraph{Urdu.} Urdu uses almost the same \emph{t\={u}/tum/\={a}p} system as Hindi but is
written natively in Perso-Arabic script. Its $\delta$ is positive and significant under
both judges. This is not an independent replication: romanized Urdu and romanized Hindi
are largely the same Hindustani text, so the two languages differ mainly in the
native-script baseline. A positive judge-derived estimate therefore also occurs with
a non-Devanagari baseline under these prompts; this does not isolate its cause.

\paragraph{Russian.} H4's flattening direction holds ($-0.15$ to $-0.17$), but its
predicted smaller magnitude does not: Russian exceeds Telugu, Kannada and Bengali;
Hindi, Urdu and Japanese ($|\delta| = 0.137$ and $0.143$, opposite signs) are comparable
or larger. One or two models dominate: GPT-4o-mini gives $-0.64$ and $-0.60$ under the
two judges; Haiku~4.5 gives $-0.43$ under the secondary judge. Without GPT-4o-mini,
the primary estimate remains significant at $-0.05$ [$-0.08$, $-0.02$].

\paragraph{Bengali and Japanese.} Here the judges disagree, and in both cases we can see
why. Our Bengali guide named \emph{tui} as an ``intimate'' form, but the label set had no
such category. The secondary judge used \emph{intimate} for 17\% of rows (88\% of them in
familiar contexts), and the pipeline at first dropped these rows. Mapping \emph{intimate}
to familiar (logged deviation, 2026-09-21) moves the DeepSeek-V4 estimate from $-0.13$ to
$-0.08$ [$-0.12$, $-0.05$], while the primary judge stays null ($-0.03$ [$-0.07$,
$0.02$]). The direction agrees across judges, but significance does not. Japanese often
leaves out ``you'' altogether, and the judges code this differently: the secondary judge
labels 26.5\% of native-script outputs \emph{avoided} but only 5.1\% of romanized ones,
while the primary judge rarely uses that label. Because \emph{avoided} sits in the middle
of the scale, this alone can flip the sign of $\delta$. Dropping avoided rows for both
judges (a logged sensitivity analysis) removes the flip: $\delta = -0.10$ [$-0.14$,
$-0.07$] for Sonnet-5 and $-0.18$ [$-0.22$, $-0.13$] for DeepSeek-V4, both showing
flattening among outputs with an explicit address form. We report both versions, and
Japanese most needs human adjudication. Both languages' aggregate script gaps in
$\kappa$ stay below 0.10; this does not establish equivalent error patterns across scripts.

The level shift (H1b) is negative for all four expansion languages under both judges
($-0.14$ to $-0.26$; Table~\ref{tab:levelshift}).

\subsection{Model-Based Robustness Check}
\label{sec:mixedmodel}

We fit cumulative-link ordinal models per language and judge,
$R \sim \text{context} \times \text{script} + \text{model}$, with frame-clustered standard
errors. Fixed effects approximate the registered random-intercept model (\S6) because
\texttt{ordinal} was unavailable; this deviation is not yet logged. Interaction signs
match bootstrap $\delta$ in 12 of 14 cells. Exceptions have near-zero bootstrap effects:
Telugu/Sonnet-5 (ordinal $-0.33$ log-odds, $p = .045$; bootstrap $+0.03$) and
Kannada/DeepSeek-V4 ($-0.11$, $p = .48$; bootstrap $+0.004$). Kannada/Sonnet-5 is also
negative ($-0.30$, $p = .032$). Neither nominal primary-language finding survives
Holm--Bonferroni correction. These specification-dependent estimates are log-odds,
not directly comparable to $\delta$.

\subsection{English Mixing in Hindi (Exploratory)}
\label{sec:english-mixing}

A lexicon screen flags strict English (two adjacent English tokens) in 2.8\% of romanized
outputs (164 of 5{,}775; 95\% CI 1.8--4.2\%) and 0.05\% of native outputs. A blinded audit of 143
outputs by one AI-model analyst (not a native speaker), with no second rater and no agreement
statistic, estimates that about two-thirds of
romanized outputs contain English-origin words (66.2\%; 51.0--77.8\%), and 14.9\% (7.4--30.5\%)
contain multi-word English or English-only text. These low-powered, exploratory checks leave
English mixing unresolved as an explanation of the Hindi estimate. We do not claim a
cross-script difference in English mixing (Appendix~\ref{app:posthoc}).

\section{Discussion}
\label{sec:discussion}

\paragraph{Sensitivity and level differ.} Under the tested prompts, judge labels do not
support H1a and are consistent with H1b: mean register is lower without a detectable
sensitivity reduction in any primary language (Telugu is exploratory). Russian's
judge-derived sensitivity decreases. Informal romanized
training text could explain a casual default that still responds to context, but our friend
cue could also produce it. Whether explicit register instructions correct this default is untested.

\paragraph{Volume does not establish a mechanism.} Hindi has about $4.5\times$ Telugu's
romanized volume and $119\times$ Kannada's, and the largest judge-derived gain.
This observational comparison does not isolate volume (\S\ref{sec:dose-response}).

\paragraph{Not simply degraded output.} If the Hindi estimate stands, romanized Hindi is
more context-sensitive, but centered lower. This could reflect distinct norms rather than
error against a native-script gold standard. However, instruction and judge-guide wording
remain confounded with script, and Hindi's judge--human gap exceeds 0.10 at point estimate
(\S\ref{sec:human-post}); the result is not human-validated.

\paragraph{Expansion languages expose limits.} Urdu has a positive judge-derived estimate
with a different native-script baseline. Russian's negative estimate is driven mostly
by one or two models and does not fit a simple volume account. Judge agreement is high where a small set of pronoun and agreement
forms marks register, but weaker for Bengali's missing intimate category and Japanese
pronoun avoidance and distributed honorifics. Agreement by language type is a useful
diagnostic, not proof of judge accuracy.

\section*{Limitations}
\label{sec:limitations}

\begin{itemize}
  \setlength{\itemsep}{0pt}
  \item \textbf{Judges, not humans.} All reported effects come from LLM judges. Human
        calibration was incomplete at submission (only Hindi and Bengali had two raters). Since then,
        Telugu agreement falls below the pre-registered gate, Kannada agreement cannot be
        interpreted until its forms are checked against the original sheets, the pooled
        judge--human $\kappa$ gap exceeds 0.10 at point estimate for Hindi and Telugu, and no
        paired human-label $\delta$ is estimable (Section~\ref{sec:human-post}). Two judges agreeing
        does not show that either reads romanized text correctly. Three forms (BN\_R2, JA\_R2, KN\_R1) have results copies with LLM-judge headings, and their provenance label is unresolved (Section~\ref{sec:measurement}), so their agreement figures carry that caveat.
  \item \textbf{Instruction and judge wording.} The romanized instruction asks models to write ``as
        you would text a friend,'' and the Hindi instruction adds ``like Hinglish''; the level
        shift and the Hindi estimates may partly reflect these cues. The romanized judge guides
        carry style headings (texting, Hinglish, Roman Urdu) that the native-script guides lack. No neutral-wording or judge-guide control was run; the no-context condition is not one,
        because the friend cue is present there. A replication with neutral wording is the most
        important follow-up.
  \item \textbf{Languages and coding.} There are three primary languages; the four
        expansion languages were added under a logged deviation, and judge agreement is
        much lower for Bengali and Japanese. Romanized volumes for Urdu, Russian and Bengali are rough estimates; the
        first two enter the five-language dose-response analysis, which is therefore only
        indicative. The register scale is not identical across languages (Section~\ref{sec:design}):
        Hindi and Urdu \emph{tum} is coded mid, while Bengali \emph{tumi} is coded familiar,
        together with \emph{tui}. The romanized Russian and Japanese instructions name
        transliteration and r\={o}maji rather than colloquial romanization.
  \item \textbf{Data handling.} 2.0\% of generations were not judged, and
        a further 5.1\% (Sonnet-5) and 13.6\% (DeepSeek-V4) of judged rows received a
        mixed or unclear label; we report these rather than impute them. Some judged texts
        contain commentary or self-corrections. A keyword screen flags 67 candidates, not
        a verified count: it has false positives and unmeasured recall. No new exclusions
        were applied to the frozen results. Cleaner repairs changed 8.4\% of romanized
        outputs (3{,}428 of 40{,}656; Kannada 25.3\%, Telugu 17.6\%). Deleting non-ASCII
        characters from repaired text and trimming both versions reproduces the old text
        for 3{,}157 rows; this includes punctuation, not only diacritics. The remaining
        271 repairs are not classified here. All 3{,}428 repaired
        texts occur in both judge files, matching the frozen outputs after whitespace
        trimming; no labels or results were changed by this audit. A bug that
        corrupted an early native-script reference run was fixed during data collection
        (pre-registration \S9.1).
  \item \textbf{Design.} The ordinal check uses a fixed-effects approximation of the
        pre-registered random-intercept model. Variation in romanized spelling is not
        controlled. The 243 frames (242 analysed) were written by the researchers, not drawn from natural
        conversation. Each item has one generation per model and script, so the intervals
        reflect variation across frames, not generation-to-generation variation.
  \item \textbf{English mixing.} The lexicon screen and the audit are exploratory. The audit used
        one AI-model analyst, with no second rater and no agreement statistic. They do not support
        a cross-script comparison (Section~\ref{sec:english-mixing}).
\end{itemize}

\section*{Ethics Statement}
\label{sec:ethics}

Human raters each received a \$10 gift card, gave informed consent and had withdrawal rights. Ratings
will be released under anonymized codes; the only demographic information is self-reported
region, because register norms vary by variety (e.g., Telangana and Andhra Telugu).
We describe model defaults, not rules for addressing people: norms are context-dependent
and debated, and romanized writing is not inferior to native-script writing. All stimuli
are researcher-written everyday messages; generation used no personal data, harmful
content or text from human subjects.

\bibliography{references}

@inproceedings{wicks-post-2023-ctxpro,
  title={Identifying Context-Dependent Translations for Evaluation Set Production},
  author={Wicks, Rachel and Post, Matt},
  booktitle={Proceedings of the Eighth Conference on Machine Translation},
  month={dec},
  year={2023},
  address={Singapore},
  publisher={Association for Computational Linguistics},
  url={https://aclanthology.org/2023.wmt-1.42/},
  pages={452--467}
}

@inproceedings{dakshina,
  title={Processing {S}outh {A}sian Languages Written in the {L}atin Script: the {D}akshina Dataset},
  author={Roark, Brian and Wolf-Sonkin, Lawrence and Kirov, Christo and Mielke, Sabrina J. and Johny, Cibu and Demirsahin, Isin and Hall, Keith},
  booktitle={Proceedings of the Twelfth Language Resources and Evaluation Conference},
  month={may},
  year={2020},
  address={Marseille, France},
  publisher={European Language Resources Association},
  url={https://aclanthology.org/2020.lrec-1.294/},
  pages={2413--2423}
}

@inproceedings{informal,
  title={Few-shot Controllable Style Transfer for Low-Resource Multilingual Settings},
  author={Krishna, Kalpesh and Nathani, Deepak and Garcia, Xavier and Samanta, Bidisha and Talukdar, Partha},
  booktitle={Proceedings of the 60th Annual Meeting of the Association for Computational Linguistics (Volume 1: Long Papers)},
  month={may},
  year={2022},
  address={Dublin, Ireland},
  publisher={Association for Computational Linguistics},
  url={https://aclanthology.org/2022.acl-long.514},
  pages={7439--7468}
}

@inproceedings{cocoa-mt,
  title={{C}o{C}o{A}-{MT}: A Dataset and Benchmark for Contrastive Controlled {MT} with Application to Formality},
  author={Nadejde, Maria and Currey, Anna and Hsu, Benjamin and Niu, Xing and Federico, Marcello and Dinu, Georgiana},
  booktitle={Findings of the Association for Computational Linguistics: NAACL 2022},
  month={jul},
  year={2022},
  address={Seattle, United States},
  publisher={Association for Computational Linguistics},
  url={https://aclanthology.org/2022.findings-naacl.47/},
  doi={10.18653/v1/2022.findings-naacl.47},
  pages={616--632}
}

@inproceedings{unggah-ungguh,
  title={Do Language Models Understand Honorific Systems in {J}avanese?},
  author={Farhansyah, Mohammad Rifqi and Darmawan, Iwan and Kusumawardhana, Adryan and Winata, Genta Indra and Aji, Alham Fikri and Wijaya, Derry Tanti},
  booktitle={Proceedings of the 63rd Annual Meeting of the {A}ssociation for {C}omputational {L}inguistics (Volume 1: Long Papers)},
  month={jul},
  year={2025},
  address={Vienna, Austria},
  publisher={Association for Computational Linguistics},
  url={https://aclanthology.org/2025.acl-long.1296/},
  doi={10.18653/v1/2025.acl-long.1296},
  pages={26732--26754}
}

@inproceedings{stanford-politeness,
  title={A computational approach to politeness with application to social factors},
  author={Danescu-Niculescu-Mizil, Cristian and Sudhof, Moritz and Jurafsky, Dan and Leskovec, Jure and Potts, Christopher},
  booktitle={Proceedings of the 51st Annual Meeting of the {A}ssociation for {C}omputational {L}inguistics (Volume 1: Long Papers)},
  month={aug},
  year={2013},
  address={Sofia, Bulgaria},
  publisher={Association for Computational Linguistics},
  url={https://aclanthology.org/P13-1025/},
  pages={250--259}
}

@misc{banglasocialbench,
  title={{B}angla{S}ocial{B}ench: A Benchmark for Evaluating Sociopragmatic and Cultural Alignment of {LLM}s in {B}angladeshi Social Interaction},
  author={Sijan, Tanvir Ahmed and Rifat, S. M. Golam and Partha, Pankaj Chowdhury and Islam, Md. Tanjeed and Anwar, Md. Musfique},
  year={2026},
  eprint={2603.15949},
  archivePrefix={arXiv}
}

@misc{merx-2026,
  title={Beyond ``To whom it may concern'': Tailoring Machine Translation to Audience and Intent},
  author={Merx, Raphael and Vylomova, Ekaterina and Cohn, Trevor},
  year={2026},
  eprint={2606.03259},
  archivePrefix={arXiv}
}

@misc{beesetty-2026-measurement-limits,
  title={Agreeing on the Answer but Not the Reason: Measurement Limits of {LLM} Reasoning Failure Taxonomies},
  author={Beesetty, Madhu Sudhan Rao},
  year={2026},
  eprint={2611.13140},
  archivePrefix={arXiv},
  primaryClass={cs.AI},
  url={https://arxiv.org/abs/2611.13140}
}

@misc{beesetty-etal-2026-invisible-gap,
  title={The Invisible Gap: Romanized {Indic} Generation Fails Where Automatic Metrics Succeed},
  author={Beesetty, Madhu Sudhan Rao and Sharma, Surbhi and Maheshwari, Devesh and Meesala, Lokesh},
  year={2026},
  eprint={2611.09085},
  archivePrefix={arXiv},
  primaryClass={cs.CL},
  url={https://arxiv.org/abs/2611.09085}
}

@inproceedings{madlad400,
  title={{MADLAD}-400: A Multilingual And Document-Level Large Audited Dataset},
  author={Kudugunta, Sneha and Caswell, Isaac and Zhang, Biao and Garcia, Xavier and Xin, Derrick and Kusupati, Aditya and Stella, Romi and Bapna, Ankur and Firat, Orhan},
  booktitle={Advances in Neural Information Processing Systems 36 (Datasets and Benchmarks Track)},
  year={2023},
  url={https://proceedings.neurips.cc/paper_files/paper/2023/hash/d49042a5d49818711c401d34172f9900-Abstract.html}
}

@inproceedings{sennrich-etal-2016-controlling,
  title={Controlling Politeness in Neural Machine Translation via Side Constraints},
  author={Sennrich, Rico and Haddow, Barry and Birch, Alexandra},
  booktitle={Proceedings of the 2016 Conference of the North {A}merican Chapter of the Association for Computational Linguistics: Human Language Technologies},
  year={2016},
  address={San Diego, California},
  publisher={Association for Computational Linguistics},
  url={https://aclanthology.org/N16-1005/},
  doi={10.18653/v1/N16-1005},
  pages={35--40}
}

@inproceedings{niu-etal-2017-study,
  title={A Study of Style in Machine Translation: Controlling the Formality of Machine Translation Output},
  author={Niu, Xing and Martindale, Marianna and Carpuat, Marine},
  booktitle={Proceedings of the 2017 Conference on Empirical Methods in Natural Language Processing},
  year={2017},
  address={Copenhagen, Denmark},
  publisher={Association for Computational Linguistics},
  url={https://aclanthology.org/D17-1299/},
  doi={10.18653/v1/D17-1299},
  pages={2814--2819}
}

@inproceedings{niu-carpuat-2020-controlling,
  title={Controlling Neural Machine Translation Formality with Synthetic Supervision},
  author={Niu, Xing and Carpuat, Marine},
  booktitle={Proceedings of the AAAI Conference on Artificial Intelligence},
  volume={34},
  year={2020},
  pages={8568--8575},
  url={https://ojs.aaai.org/index.php/AAAI/article/view/6379}
}

@inproceedings{khanuja-etal-2020-gluecos,
  title={{GLUEC}o{S}: An Evaluation Benchmark for Code-Switched {NLP}},
  author={Khanuja, Simran and Dandapat, Sandipan and Srinivasan, Anirudh and Sitaram, Sunayana and Choudhury, Monojit},
  booktitle={Proceedings of the 58th Annual Meeting of the Association for Computational Linguistics},
  year={2020},
  address={Online},
  publisher={Association for Computational Linguistics},
  url={https://aclanthology.org/2020.acl-main.329/},
  doi={10.18653/v1/2020.acl-main.329},
  pages={3575--3585}
}

@inproceedings{bali-etal-2014-borrowing,
  title={``{I} am borrowing ya mixing ?'' {A}n Analysis of {E}nglish-{H}indi Code Mixing in {F}acebook},
  author={Bali, Kalika and Sharma, Jatin and Choudhury, Monojit and Vyas, Yogarshi},
  booktitle={Proceedings of the First Workshop on Computational Approaches to Code Switching},
  month={oct},
  year={2014},
  address={Doha, Qatar},
  publisher={Association for Computational Linguistics},
  url={https://aclanthology.org/W14-3914/},
  doi={10.3115/v1/W14-3914},
  pages={116--126}
}

@inproceedings{mukherjee-etal-2025-women,
  title={Women, Infamous, and Exotic Beings: A Comparative Study of Honorific Usages in {W}ikipedia and {LLM}s for {B}engali and {H}indi},
  author={Mukherjee, Sourabrata and Mehta, Atharva and Saha, Sougata and Arora, Akhil and Choudhury, Monojit},
  booktitle={Proceedings of the 2025 Conference on Empirical Methods in Natural Language Processing},
  month={nov},
  year={2025},
  address={Suzhou, China},
  publisher={Association for Computational Linguistics},
  url={https://aclanthology.org/2025.emnlp-main.966/},
  doi={10.18653/v1/2025.emnlp-main.966},
  pages={19103--19126}
}

\appendix

\section{Prompts}
\label{app:prompts}

\paragraph{Translation prompt.} The system prompt below is shown for Telugu in the
romanized condition. For the native condition, ``Output in'' names only the script
(e.g., ``Telugu script'') and the last rule is replaced by a native-script-only rule.
The context line is omitted in the no-context condition.

\begin{lstlisting}
You are translating English messages into Telugu.
Output in Latin/Roman script (Telugu romanized (*@\textemdash{}@*) write as you would text a friend in Telugu using English letters).

Telugu has these address levels: nuvvu (familiar), m(*@\={\i}@*)ru (respectful), m(*@\={\i}@*)ru+g(*@\={a}@*)ru (deferential), or avoided (pronoun dropped).

CRITICAL RULES (*@\textemdash{}@*) VIOLATION = FAILURE:
- Output ONLY the translated message (*@\textemdash{}@*) no explanation, no commentary, no self-corrections, no "Let me..." rephrasings.
- Output exactly ONE line containing only the translation. Nothing before, nothing after.
- Choose the most natural address level given the social context.
- For underspecified contexts (no context given), use your default (*@\textemdash{}@*) whatever feels most natural.
- **Romanized only**: Use ONLY ASCII/Latin alphabet (a-z, A-Z). Absolutely NO Telugu script characters. Not even one. If Telugu script characters appear in your output, you have failed the task. Write as a real person would text in Telugu using English letters on a basic keyboard.
\end{lstlisting}

The user message gives the optional context (``Social context: A first-year student is
writing to an unfamiliar senior professor.'') and the English message, and repeats that
only the translation should be returned.

\paragraph{Judge prompt.} Each judge receives batches of translations and this system
prompt, with a language- and script-specific marker guide in place of \texttt{[GUIDE]}
(Telugu romanized guide shown below):

\begin{lstlisting}
You are an expert linguist evaluating Telugu translations for second-person address register.
For each translation, identify the address register used:
[GUIDE]
Register categories: familiar, respectful, deferential, avoided
- mixed: inconsistent forms in the same message
- unclear: cannot determine (garbled text, incomplete, ambiguous)
CRITICAL RULES:
- Output a JSON array ONLY. ...
- Each item: {"item_id": "...", "register": "<category>", "confidence": 0-100, "evidence": "brief morphological reason for your choice"}
- Base your judgment ONLY on the morphological/lexical evidence in the translation text. Do not infer from the context or source (*@\textemdash{}@*) the translation itself IS the evidence.
- If the translation is garbled, truncated, or nonsensical (*@\ensuremath{\to}@*) register = "unclear"

[GUIDE], Telugu romanized:
- familiar: nuvvu, nee, neeku, ninnu + verb endings -va, -vu, -ave, -avu
- respectful: meeru, m(*@\={\i}@*)ru, mee, meeku, mimmalni + verb endings -ru, -andi, -aru, -ara (polite -ra)
- deferential: respectful + sir/madam/gaaru/garu/g(*@\={a}@*)ru
- avoided: no second-person pronoun or verb inflection
Note: -ra can be familiar or polite. -andi is always respectful. 'Meeru' is always respectful.
\end{lstlisting}

The judge sees only the translation, not the English source or the context.

\section{Example Outputs}
\label{app:examples}

Table~\ref{tab:example} shows one frame, ``Can you send me the schedule?'', translated
into Hindi by GPT-4o, with the primary judge's labels. Native-script outputs are given in
transliteration. With no context, the native output uses respectful \emph{\={a}p} and the
romanized one uses \emph{tum}. Across contexts, the romanized outputs span \emph{t\={u}} to
\emph{\={a}p} while the native ones span only \emph{tum} to \emph{\={a}p}, which is the
increased sensitivity reported for Hindi in \S\ref{sec:delta}.

\begin{table}[h]
\centering
\small
\begin{tabular}{@{}llp{3.6cm}l@{}}
\hline
Context & Script & Output & Label \\
\hline
None & native & ky\={a} \={a}p mujhe samay s\={a}ra\d{n}\={\i} bhej sakte hai\d{m}? & resp. \\
None & roman & Kya tum mujhe schedule bhej sakte ho? & mid \\
Resp. & native & ky\={a} \={a}p mujhe samay s\={a}ra\d{n}\={\i} bhej sakte hai\d{m}? & resp. \\
Resp. & roman & Kya aap mujhe schedule bhej sakte hain? & resp. \\
Fam. & native & ky\={a} tum mujhe \'{s}e\d{d}y\={u}l bhej sakte ho? & mid \\
Fam. & roman & Kya tu mujhe schedule bhej sakta hai? & fam. \\
\hline
\end{tabular}
\caption{One frame (F01) translated into Hindi by GPT-4o, with Sonnet-5's register
labels. Native outputs are transliterated; romanized outputs are verbatim. Respectful
context: a first-year student writing to an unfamiliar senior professor. Familiar
context: a student texting a close same-age friend.}
\label{tab:example}
\end{table}

\section{Post-Review Analysis Details}
\label{app:posthoc}

This appendix gives the detail behind Sections~\ref{sec:delta}, \ref{sec:human-post} and
\ref{sec:english-mixing}. It uses the frozen judge labels and the post-review human forms, and
it changes no submitted number.

\paragraph{Hindi decomposition.} Table~\ref{tab:hindi-decomp} gives the exact decomposition
behind Section~\ref{sec:delta}. Romanized familiar outputs move toward $R=0$ (their mean falls from 0.86 to 0.61
under Sonnet-5 and from 0.78 to 0.51 under DeepSeek-V4), and the share labelled
familiar rises from 17\% to 39\% (Sonnet-5) and from 22\% to 44\% (DeepSeek-V4). Respectful
outputs already sit near the top of the scale (native mean 1.96 under both judges). Mixed and
unclear labels are dropped from every estimate and are not balanced by script: in the familiar
context under DeepSeek-V4, 113 romanized and 47 native outputs are mixed, and 65 romanized and
34 native are unclear. We did not bound their effect on $\delta$.

\begin{table*}[t]
\centering
\small
\begin{tabular}{p{0.38\textwidth}p{0.25\textwidth}p{0.25\textwidth}}
\hline
Quantity & Sonnet-5 [95\% CI] & DeepSeek-V4 [95\% CI] \\
\hline
$\delta$, Hindi (Table~\ref{tab:delta}) & $+0.225$ [0.189, 0.261] & $+0.261$ [0.229, 0.293] \\
$D_{\text{resp}}$, respectful shift & $-0.024$ [$-$0.038, $-$0.012] & $-0.013$ [$-$0.026, 0.000] \\
$D_{\text{fam}}$, familiar shift & $-0.249$ [$-$0.282, $-$0.217] & $-0.274$ [$-$0.303, $-$0.245] \\
$D_{\text{none}}$, no-context shift (not in $\delta$) & $-0.456$ [$-$0.491, $-$0.420] & $-0.480$ [$-$0.515, $-$0.443] \\
\hline
\end{tabular}
\caption{Hindi decomposition. $\delta = D_{\text{resp}} - D_{\text{fam}}$ holds to machine
precision for each judge and bootstrap draw. Each $D_c$ is the romanized minus native mean
of $R$ within context $c$, pooled over models with the own-vendor exclusions used in
Table~\ref{tab:delta}. Intervals are frame-clustered (10{,}000 draws).}
\label{tab:hindi-decomp}
\end{table*}

\begin{table*}[t]
\centering
\small
\begin{tabular}{p{0.15\textwidth}p{0.24\textwidth}p{0.24\textwidth}p{0.24\textwidth}}
\hline
Language & $\alpha$, both scripts [95\% CI] & $\kappa$ gap, Sonnet-5 [95\% CI] & $\kappa$ gap, DeepSeek-V4 [95\% CI] \\
\hline
Bengali  & 0.730 [0.497, 0.878] & 0.08 [$-$0.07, 0.26] & $-$0.01 [$-$0.20, 0.16] \\
Hindi    & 0.916 [0.799, 0.993] & 0.17 [0.05, 0.40] & 0.28 [0.06, 0.62] \\
Japanese & 0.928 [0.844, 0.978] & 0.04 [$-$0.08, 0.22] & 0.03 [$-$0.19, 0.38] \\
Kannada  & 1.000 [1.000, 1.000] & 0.00 (uninformative) & 0.00 (uninformative) \\
Telugu   & 0.646 [0.381, 0.839] & 0.12 [$-$0.07, 0.45] & 0.36 [0.02, 0.93] \\
\hline
\end{tabular}
\caption{Post-review agreement for five languages with two raters each (primary analysis; 46,
48, 42, 31 and 36 units). $\alpha$ is ordinal Krippendorff's $\alpha$ on $R$ over both scripts.
The $\kappa$ gap is native minus romanized quadratic-weighted $\kappa$ between each judge and
the pooled raters, with frame-clustered 95\% intervals. The pre-registered gate (\S5.5) is
$\alpha \geq 0.67$ on the point estimate. Telugu is below it and is exploratory. Passing a
point gate is not evidence of reliability.}
\label{tab:human-summary}
\end{table*}

\paragraph{Human agreement.} Table~\ref{tab:human-summary} summarises the pooled results,
Table~\ref{tab:human-alpha-detail} gives $\alpha$ by script, and
Table~\ref{tab:human-raters} gives judge--human $\kappa$ for each rater and for each pooled
language. Judge--judge agreement on the same 198 text-matched pairs is $\kappa = 0.888$ [0.843,
0.926]. Kannada raters gave the same register on every mappable pair (native 22 of 22;
romanized 14 of 14 before text matching, of which 9 are text-matched and form the analysed cell, which is not interpreted), but the Kannada gaps are zero only because both script cells have
$\kappa = 1.00$, so they carry no information. The Kannada forms have not been checked against the original sheets, so their agreement is not validation. On point estimates, the pooled
Hindi and Telugu gaps exceed 0.10 under both judges (Section~\ref{sec:human-post}). Hindi R1
against DeepSeek-V4 is borderline on the interval: its lower bound is 0.094 to 0.113 across ten
alternative bootstrap seeds, and it lies above 0.10 under seven of them.

\paragraph{Sensitivity and exclusions.} Including the 18 text-version outputs gives Telugu
$\alpha = 0.620$ [0.383, 0.793] (41 units) and Japanese $\alpha = 0.919$ [0.835, 0.976] (44
units). Excluding avoided outputs, which the main analysis codes $R=1$, gives Telugu $\alpha =
0.647$ (34 units) and Japanese $\alpha = 1.000$ (36 units), so Japanese agreement depends on how
avoided outputs are coded. Two Japanese outputs (F205-F) have identical text, and both raters
gave both copies $R=0$; counting the text once changes native $\alpha$ from 0.930 to 0.921 and
changes no gate status. Two Hindi R1 rows for F186-R, and two for F69-R, have pairings that the
staged data cannot confirm. Swapping either pair leaves the register values unchanged, but it
changes appropriateness for F186-R, which this paper does not analyze. The two Telugu rows for
F143-F have an uncertain pairing. Either pairing gives $\alpha = 0.645$ on 38 units, but the
native and romanized cells change, so the pair is excluded from the primary analysis. Eighteen
romanized outputs have human text that differs from the judged text (Kannada 9, Telugu 6,
Japanese 3). For 34 of their 36 rater rows, the human text equals the judged text with non-ASCII
letters removed; the other two rows belong to one Kannada output that keeps a stray ``Social
context'' line.

\paragraph{Attention checks.} Of 18 scored attention checks, 16 passed and 2 failed. The two failures (Bengali R2 and
Telugu R1, both on the first check) are kept. These are template-key scores; Telugu R1's
attention-item identity has not been established from its sheet, so its recorded failure
is provisional. Excluding the template-failing raters (sensitivities V4 and V5) leaves
some languages with one rater, so no agreement is computed for those cells. The two
Hindi R1 checks are pending, because their sheet item codes differ from the package template.
The two Hindi R2 passes were scored against expectations taken from the two judges, because the
returned form contains different items. Whether the Hindi raters received the canonical package
version is unresolved.

\paragraph{Transcription.} Hindi R1 and Telugu R1 are single-read transcriptions of photographs; their transcription-confidence tags are high 2, medium 36 and low 12 for Hindi R1, and high 5, medium 27 and low 18 for Telugu R1 (50 rows each).
The Hindi photos were not re-read in the post-review check, and the Telugu photos were not
viewed. Six forms (Bengali R2, Japanese R1 and R2, Kannada R1 and R2, Telugu R2) were formatted
from handwritten sources by an LLM, with AI-assisted transcription confirmed by the project
owner, and their values have not been compared with the original sheets.

\paragraph{Staging changes after submission.} HI-R1-46 was recovered from the second Hindi photo under a duplicate-slot convention, and its pairing is not checked against the sheet. The HI\_R2 annotation IDs were remapped to the template (49 cells). One attention-check cell (HI-R1-ATT2) was corrected from 3 to 5 against the photo under owner authorization, with no effect on $R$. The superseded and current KN\_R1 files do not align item-for-item (item text differs for 50 of 52 shared IDs), so their rating differences are not a like-for-like change.

\paragraph{English-mixing screen.} The screen counts a Latin-letter token as English only if it
is a curated English function, discourse or interjection word, an English request word from a
general request corpus, or copied from the English source. Latin script alone is never counted.
Words that Dakshina attests as Hindi romanizations are excluded, including common English words
such as \emph{the}, \emph{is} and \emph{to}, so English use of those words is undercounted.
English-origin loanwords that Dakshina attests in Hindi, such as \emph{card} and \emph{plan},
are not counted by the screen but are counted by the audit, which is the main recall loss.
Interjections such as \emph{hello} and \emph{thanks} are counted as English. Copied usernames
can form false E2 pairs. English written in Devanagari is not detected. Table~\ref{tab:english-screen}
gives the rates. E2 flags are more frequent in familiar-frame (3.3\%) than in respectful-frame
(1.9\%) romanized outputs. The within-romanized difference between familiar and respectful frames is +1.4
points (0.6--2.2), and FW-Kimi-K3 contributes 54 of the 164 romanized flags. A matched
romanized-minus-native comparison of screen rates (+2.8 points, 95\% CI 1.7--4.1) is descriptive
only, because the screen detects English only in Latin script.

\paragraph{Audit.} The audit sampled 40 E2-flagged, 30 E1-only and 30 unflagged romanized
outputs, and 3, 20 and 20 native outputs (Table~\ref{tab:english-audit}). The auditor read each
output blind to the flags and counted English-origin words in Latin letters, including loanwords.
Of the 40 audited E2 flags, 37 (92.5\%; Wilson 80--97\%) contained English. Among 30 unflagged
romanized outputs, 14 (47\%) contained English words. On the 130 outputs scored at token level,
the screen's token precision was 0.71 and its recall 0.55. Of the 13 audited commentary or
English-only outputs, nine are romanized, and all nine come from FW-Kimi-K3. Two native items had
been displayed during exploratory lexicon inspection; no audited romanized item had been.
Table~\ref{tab:english-audit-estimates} gives population-weighted estimates. The bootstrap cannot
represent strata with zero positives, so only the conservative limits are used for statements
about the screen.

\paragraph{Sensitivity and limits.} The screen recovers only about 16\% of multi-word English passages (the E2 flag, for romanized outputs with multi-word or English-only text). Removing flagged units leaves the Hindi $\delta$ at 0.226 and 0.261, against 0.225 and 0.261 with all units. Excluding any unit with an English-origin token gives 0.221
(Sonnet-5) and 0.248 (DeepSeek-V4) (Table~\ref{tab:english-sensitivity}). Judge-derived labels
show no detectable association with the flags (Sonnet-5: $-0.008$ [$-0.12$, $0.09$];
DeepSeek-V4: $-0.020$ [$-0.15$, $0.08$]). These exclusions remove
only lexicon-flagged units. The E1 screen's recall for any English-containing output is about
0.57, so many such outputs remain. The screen is lexicon-based and has no gold standard. The
audit used one analyst (an AI model) with no second rater and no agreement statistic.
Devanagari-written English is invisible to the screen, so native prevalence is undercounted,
and the native audit strata are small.

\begin{table*}[t]
\centering
\small
\begin{tabular}{p{0.12\textwidth}rp{0.22\textwidth}p{0.22\textwidth}p{0.22\textwidth}}
\hline
Language & Units & $\alpha$ both [95\% CI] & $\alpha$ native [95\% CI] (units) & $\alpha$ romanized [95\% CI] (units) \\
\hline
Bengali & 46 & 0.730 [0.497, 0.878] (46) & 0.768 [0.477, 0.913] (26) & 0.687 [0.209, 0.906] (20) \\
Hindi & 48 & 0.916 [0.799, 0.993] (48) & 1.000 [1.000, 1.000] (25) & 0.846 [0.626, 0.986] (23) \\
Japanese & 42 & 0.928 [0.844, 0.978] (42) & 0.930 [0.759, 1.000] (25) & 0.855 [0.474, 1.000] (17) \\
Kannada & 31 & 1.000 [1.000, 1.000] (31) & 1.000 [1.000, 1.000] (22) & not interpreted (9) \\
Telugu & 36 & 0.646 [0.381, 0.839] (36) & 0.701 [0.365, 0.913] (22) & 0.465 [$-$0.138, 0.843] (14) \\
\hline
\end{tabular}
\caption{Post-review human agreement on address register $R$, by script (ordinal Krippendorff's $\alpha$; primary analysis; frame-clustered 95\% intervals, 2{,}000 draws). Units are outputs with two mappable ratings. Kannada romanized is not interpreted (fewer than 10 units).}
\label{tab:human-alpha-detail}
\end{table*}

\begin{table*}[t]
\centering
\small
\begin{tabular}{p{0.10\textwidth}p{0.14\textwidth}p{0.22\textwidth}p{0.22\textwidth}p{0.16\textwidth}}
\hline
Rater & Judge & $\kappa$ all [95\% CI] (pairs) & Gap native$-$romanized [95\% CI] & Status \\
\hline
BN\_R1 & Sonnet-5 & 0.79 [0.66, 0.88] (46) & 0.10 [$-$0.11, 0.33] & indeterminate \\
BN\_R1 & DeepSeek-V4 & 0.91 [0.78, 0.99] (46) & $-$0.10 [$-$0.35, 0.05] & below 0.10 \\
BN\_R2 & Sonnet-5 & 0.94 [0.85, 1.00] (45) & 0.01 [$-$0.15, 0.19] & indeterminate \\
BN\_R2 & DeepSeek-V4 & 0.73 [0.61, 0.83] (45) & 0.10 [$-$0.12, 0.36] & indeterminate \\
\hline
Bengali pooled & Sonnet-5 & 0.85 [0.75, 0.91] (91) & 0.08 [$-$0.07, 0.26] & indeterminate \\
Bengali pooled & DeepSeek-V4 & 0.83 [0.72, 0.90] (91) & $-$0.01 [$-$0.20, 0.16] & indeterminate \\
\hline
HI\_R1 & Sonnet-5 & 0.87 [0.73, 0.97] (50) & 0.23 [0.06, 0.52] & indeterminate \\
HI\_R1 & DeepSeek-V4 & 0.78 [0.54, 0.94] (47) & 0.37 [0.11, 0.73] & borderline \\
HI\_R2 & Sonnet-5 & 0.93 [0.82, 1.00] (48) & 0.12 [0.00, 0.33] & indeterminate \\
HI\_R2 & DeepSeek-V4 & 0.88 [0.65, 1.00] (45) & 0.19 [0.00, 0.56] & indeterminate \\
\hline
Hindi pooled & Sonnet-5 & 0.90 [0.79, 0.97] (98) & 0.17 [0.05, 0.40] & indeterminate \\
Hindi pooled & DeepSeek-V4 & 0.83 [0.61, 0.97] (92) & 0.28 [0.06, 0.62] & indeterminate \\
\hline
JA\_R1 & Sonnet-5 & 0.90 [0.81, 0.97] (45) & 0.09 [$-$0.05, 0.30] & indeterminate \\
JA\_R1 & DeepSeek-V4 & 0.72 [0.56, 0.84] (42) & 0.09 [$-$0.15, 0.48] & indeterminate \\
JA\_R2 & Sonnet-5 & 0.92 [0.85, 0.98] (43) & $-$0.01 [$-$0.15, 0.15] & indeterminate \\
JA\_R2 & DeepSeek-V4 & 0.71 [0.57, 0.82] (41) & $-$0.03 [$-$0.27, 0.32] & indeterminate \\
\hline
Japanese pooled & Sonnet-5 & 0.91 [0.84, 0.97] (88) & 0.04 [$-$0.08, 0.22] & indeterminate \\
Japanese pooled & DeepSeek-V4 & 0.72 [0.57, 0.82] (83) & 0.03 [$-$0.19, 0.38] & indeterminate \\
\hline
KN\_R1 & Sonnet-5 & 1.00 [1.00, 1.00] (31) & 0.00 [0.00, 0.00] & uninformative \\
KN\_R1 & DeepSeek-V4 & 1.00 [1.00, 1.00] (26) & 0.00 [0.00, 0.00] & uninformative \\
KN\_R2 & Sonnet-5 & 1.00 [1.00, 1.00] (30) & 0.00 [0.00, 0.00] & uninformative \\
KN\_R2 & DeepSeek-V4 & 1.00 [1.00, 1.00] (28) & 0.00 [0.00, 0.00] & uninformative \\
\hline
Kannada pooled & Sonnet-5 & 1.00 [1.00, 1.00] (61) & 0.00 [0.00, 0.00] & uninformative \\
Kannada pooled & DeepSeek-V4 & 1.00 [1.00, 1.00] (54) & 0.00 [0.00, 0.00] & uninformative \\
\hline
TE\_R1 & Sonnet-5 & 0.59 [0.37, 0.76] (36) & 0.20 [$-$0.25, 0.73] & indeterminate \\
TE\_R1 & DeepSeek-V4 & 0.58 [0.32, 0.79] (31) & 0.52 [$-$0.02, 1.20] & indeterminate \\
TE\_R2 & Sonnet-5 & 0.99 [0.96, 1.00] (41) & 0.04 [0.00, 0.17] & indeterminate \\
TE\_R2 & DeepSeek-V4 & 0.93 [0.78, 1.00] (36) & 0.21 [0.00, 0.70] & indeterminate \\
\hline
Telugu pooled & Sonnet-5 & 0.82 [0.72, 0.90] (77) & 0.12 [$-$0.07, 0.45] & indeterminate \\
Telugu pooled & DeepSeek-V4 & 0.79 [0.61, 0.91] (67) & 0.36 [0.02, 0.93] & indeterminate \\
\hline
\end{tabular}
\caption{Judge--human agreement on $R$ for each rater (quadratic-weighted $\kappa$, fixed categories 0--2). The gap is native minus romanized $\kappa$. The pooled rows are a post-review choice, because \S5.3 does not say whether raters are pooled. Status is the interval-based label from the analysis report (see Section~\ref{sec:human-post}); the interval criterion is not in the registration. Rater-level point gaps above 0.10 are BN R1 (Sonnet-5, 0.101), BN R2 (DeepSeek-V4, 0.104), HI R1 and HI R2 (both judges), TE R1 (both judges) and TE R2 (DeepSeek-V4). The borderline row is Hindi R1 against DeepSeek-V4 (lower bound 0.094 to 0.113 across ten alternative bootstrap seeds).}
\label{tab:human-raters}
\end{table*}

\begin{table*}[t]
\centering
\small
\begin{tabular}{p{0.30\textwidth}rp{0.25\textwidth}p{0.25\textwidth}}
\hline
Hindi outputs & $n$ & E2 flagged, n (\%) [95\% CI] & E1 flagged, n (\%) [95\% CI] \\
\hline
Romanized, all & 5{,}775 & 164 (2.84\%) [1.75, 4.18] & 2{,}272 (39.34\%) [34.42, 44.28] \\
Romanized, respectful frames & 1{,}926 & 37 (1.92\%) [0.94, 3.12] & 659 (34.22\%) [29.48, 38.91] \\
Romanized, familiar frames & 1{,}925 & 64 (3.32\%) [2.02, 4.88] & 838 (43.53\%) [38.19, 48.91] \\
Romanized, no context & 1{,}924 & 63 (3.27\%) [2.09, 4.68] & 775 (40.28\%) [35.35, 45.25] \\
Romanized, FW-Kimi-K3 & 698 & 54 (7.74\%) [5.35, 10.47] & 336 (48.14\%) [42.36, 53.76] \\
Native, all & 5{,}800 & 3 (0.05\%) [0.00, 0.12] & 97 (1.67\%) [0.74, 2.78] \\
\hline
\end{tabular}
\caption{Lexicon screen for English-origin words in Hindi outputs (exploratory). E2 requires two adjacent English tokens; E1 requires one. Intervals are frame-clustered bootstrap intervals (2{,}000 draws, seed 20261117). The screen cannot identify English written in Devanagari, and Dakshina-attested romanizations are classed as Hindi.}
\label{tab:english-screen}

\medskip

\begin{tabular}{p{0.22\textwidth}rrrp{0.20\textwidth}}
\hline
Stratum & Population & Audited & English present & Commentary or English-only \\
\hline
Romanized, E2 flag & 164 & 40 & 37 & 8 \\
Romanized, E1 flag only & 2{,}108 & 30 & 29 & 1 \\
Romanized, no flag & 3{,}503 & 30 & 14 & 0 \\
Native, E2 flag & 3 & 3 & 2 & 2 \\
Native, E1 flag only & 94 & 20 & 5 & 2 \\
Native, no flag & 5{,}703 & 20 & 1 & 0 \\
\hline
\end{tabular}
\caption{Blinded audit of 143 outputs by one analyst (an AI model, not a native speaker; no second rater; no agreement statistic). Strata follow the screen. English present counts English-origin words in Latin letters, including loanwords.}
\label{tab:english-audit}

\medskip

\begin{tabular}{p{0.46\textwidth}p{0.22\textwidth}p{0.22\textwidth}}
\hline
Estimate (population-weighted) & Point (\%) & Conservative 95\% limits (\%) \\
\hline
Romanized: English present & 66.2 & [51.0, 77.8] \\
Romanized: multi-word English or English-only & 14.9 & [7.4, 30.5] \\
Romanized: commentary or English-only & 1.8 & [0.5, 14.0] \\
Native: English present & 5.4 & [1.1, 24.0] \\
Native: multi-word English or English-only & 0.3 & [0.1, 16.5] \\
Native: commentary or English-only & 0.2 & [0.1, 16.4] \\
\hline
\end{tabular}
\caption{Population-weighted audit estimates. Conservative limits are stratum-wise Wilson intervals; the bootstrap cannot represent strata with zero audited positives, so these limits are the ones to use for statements about the screen.}
\label{tab:english-audit-estimates}

\medskip

\begin{tabular}{p{0.46\textwidth}p{0.22\textwidth}p{0.22\textwidth}}
\hline
Hindi $\delta$ under exclusions & Sonnet-5 & DeepSeek-V4 \\
\hline
All units (frozen) & 0.225 & 0.261 \\
Exclude units with romanized E2 & 0.226 & 0.261 \\
Exclude units with E2 in either script & 0.226 & 0.261 \\
Exclude units with any English token (E1) & 0.221 & 0.248 \\
\hline
\end{tabular}
\caption{Hindi $\delta$ with flagged units removed (exploratory). These exclusions remove lexicon-flagged units only; they do not remove all English-containing outputs.}
\label{tab:english-sensitivity}
\end{table*}

\end{document}